\documentclass[letterpaper]{article}
\usepackage{aaai2027}
\usepackage[hyphens]{url}
\usepackage{graphicx}
\usepackage{natbib}
\usepackage{caption}
\usepackage{amsmath}
\usepackage{amssymb}
\usepackage{bm}
\usepackage{booktabs}
\usepackage{multirow}
\usepackage{xspace}
\usepackage{subcaption}

\newcommand{\MethodShort}{BiDA}
\newcommand{\MethodFull}{Bidirectional Adaptation}
\newcommand{\mname}{\textsc{\MethodShort}}
\newcommand{\name}{\textsc{\MethodShort}\xspace}
\newcommand{\MethodIntro}{\MethodFull\ (\mname) for CLIP-based CIL}
\newcommand{\PaperTitle}{Bidirectional Adaptation for CLIP-Based Class-Incremental Learning}

\newcommand{\ie}{\emph{i.e.}}

\DeclareMathOperator*{\argmin}{arg\,min}

\title{\PaperTitle}
\author{Chang-Heng Yi\textsuperscript{1,2},
    Da-Wei Zhou\textsuperscript{1,2}\corresponding
}
\affiliations{\textsuperscript{1}School of Artificial Intelligence, Nanjing University\\
    \textsuperscript{2}National Key Laboratory for Novel Software Technology, Nanjing University\\
    \{yich, zhoudw\}@lamda.nju.edu.cn
}

\begin{document}

\maketitle

\begin{abstract}
    Class-incremental learning (CIL) requires a model to recognize emerging classes without forgetting previously learned ones.
    Vision-language models such as CLIP provide a promising foundation for CIL because large-scale pretraining yields transferable visual and semantic representations.
    To enhance the continual learning ability of CLIP, existing methods often adapt only one modality or optimize the two modalities independently. However, we find that textual features are relatively compact, whereas visual features exhibit greater variation. Ignoring this distributional discrepancy can result in insufficiently coordinated adaptation, leading to cross-modal mismatch and aggravating forgetting during incremental learning.
    We therefore propose \MethodIntro, adapting the two branches in different yet coordinated ways. By enriching the textual input with visual information, we obtain more reliable textual representations. We further utilize the refined textual representations to adjust the visual feature distribution. Since continual updates may disrupt the established cross-modal interactions, we employ gradient projection to preserve the responses of the shared cross-modal mappings on retained historical subspaces. Extensive experiments across nine CIL benchmarks demonstrate that \name achieves state-of-the-art performance. 
\end{abstract}

\begin{links}
    \textbf{Code}\thinspace\textendash\thinspace\url{https://github.com/LAMDA-CL/AAAI2027-BIDA}
\end{links}

\section{Introduction}
\label{sec:introduction}
Deep neural networks have achieved remarkable success in visual recognition \cite{lecun2015deep}, largely under the offline assumption that all training data and classes are available in advance. In many real systems, however, data arrive sequentially, and new categories emerge over time \cite{de2021continual}. Class-incremental learning (CIL) \cite{zhou2024class,rebuffi2017icarl} addresses this setting by learning new classes without retraining from scratch. Its central challenge is catastrophic forgetting, as adapting to newly introduced classes can substantially degrade performance on previously learned ones \cite{french1999catastrophic,kirkpatrick2017overcoming}. Pretrained models \cite{zhou2024continual,zhou2023revisiting,zhao2024safe,tan2024semantically} offer a promising foundation because their pretrained representations transfer well to new categories. Among pretrained vision-language models \cite{jia2021scaling}, CLIP \cite{radford2021learning} is particularly suitable for CIL due to its strong zero-shot capability. It classifies images by matching their visual embeddings with class-name embeddings in a shared space.

\begin{figure}[!t]
\centering
\begin{subfigure}[b]{0.44\linewidth}
    \centering
    \includegraphics[width=\linewidth]{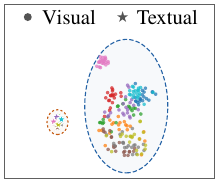}\par
    \phantomsubcaption\label{fig:modality_discrepancy_a}
    \caption*{\normalsize (\thesubfigure) Vanilla CLIP}
\end{subfigure}\hfill
\begin{subfigure}[b]{0.54\linewidth}
    \centering
    \fontsize{10}{10}\selectfont
    \setlength{\tabcolsep}{1.5pt}
    \renewcommand{\arraystretch}{1.054}
    \begin{tabular}{@{}lccc@{}}
        \toprule
        Dataset & Textual & Visual & T/V\\
        \midrule
    Aircraft  & 0.11 & 1.28 & 0.09 \\
    Cars      & 0.09 & 1.36 & 0.07 \\
    CUB       & 0.08 & 1.34 & 0.06 \\
    UCF    & 0.10 & 1.31 & 0.08 \\
    CIFAR100 & 0.10 & 1.30 & 0.08 \\
    Food   & 0.12 & 1.33 & 0.09 \\
        \bottomrule
    \end{tabular}
    \par\vspace{1.63pt}
    \phantomsubcaption\label{fig:projected_compactness_b}
    \caption*{\normalsize (\thesubfigure) Cross-dataset compactness}
\end{subfigure}
\caption{Cross-modal discrepancy in the joint t-SNE space. (a) We visualize the embeddings of ten classes sampled from Aircraft using the frozen pretrained CLIP model before continual adaptation. (b) Projected inter-class distances compare textual and visual embeddings across six datasets.}
\label{fig:collaboration_motivation}
\end{figure}

Although pretrained CLIP \cite{radford2021learning} learns strong image--text
alignment, its frozen representations may not readily adapt to emerging
classes~\citep{zhou2025unifying}. Existing methods often adapt only one modality~\cite{wang2023attriclip,huang2024class} or perform dual-modal adaptation through separate pathways~\cite{zhou2025external}. RAPF \cite{huang2024class} leverages textual relations to learn more discriminative visual representations, but only adapts the visual branch without using visual information to adjust the textual representations. ENGINE \cite{zhou2025external} separately injects external knowledge into the visual and textual branches, enriching both modalities for emerging classes while leaving the two adaptation pathways independent.

However, we find a clear distributional discrepancy between the two modalities in CLIP. Although CLIP maps images and text into a shared space for classification, textual embeddings are relatively compact, whereas visual embeddings are considerably more dispersed. Figure~\ref{fig:collaboration_motivation}(a) visualizes this discrepancy using t-SNE~\cite{van2008visualizing} on ten FGVC-Aircraft classes~\cite{maji2013fine}, while Figure~\ref{fig:collaboration_motivation}(b) compares the relative dispersion of the two modalities in the projected t-SNE space across six datasets.

These observations suggest that continual adaptation should treat the two modalities differently while coordinating their updates. During continual updates, the interactions established by this 
collaboration should also be preserved to prevent subsequent tasks from
overwriting previously learned knowledge and thereby mitigate forgetting.

We therefore propose \MethodIntro, adapting the two branches in different yet
coordinated ways.  Visual information is incorporated into the
textual input to obtain more reliable textual representations. We further
utilize the textual representations to adjust the visual embedding
distribution. To prevent continual updates from disrupting the established
interaction, we employ gradient projection to preserve the responses of the
shared cross-modal mappings on retained historical subspaces. Extensive
experiments demonstrate state-of-the-art performance across nine diverse CIL
benchmarks.

\section{Related Work}
\label{sec:related}

\noindent\textbf{Class-Incremental Learning (CIL).}
CIL learns classes sequentially while retaining knowledge of earlier ones. Its main challenge is catastrophic forgetting, where learning new classes degrades performance on previously learned classes \cite{french1999catastrophic,kirkpatrick2017overcoming}. Existing methods address this problem through regularization, distillation, rehearsal, or model expansion. Regularization methods constrain parameters important to previous tasks, as in EWC \cite{kirkpatrick2017overcoming}, SI \cite{zenke2017continual}, and MAS \cite{aljundi2018memory}. Distillation methods preserve earlier predictions or representations, including LwF \cite{li2017learning} and PODNet \cite{douillard2020podnet}. Rehearsal methods such as iCaRL~\cite{rebuffi2017icarl} and GEM~\cite{lopez2017gradient} revisit stored samples. DER~\cite{yan2021dynamically} expands the backbone across tasks, while FOSTER~\cite{wang2022foster} compresses the expanded model to limit its size.

\noindent\textbf{CLIP-Based CIL.}
CLIP-based CIL methods use prompts, adapters, fusion, or semantic guidance to balance adaptation and retention. RAPF~\cite{huang2024class} uses textual class relations to adjust affected visual representations and fuses adapter parameters across tasks. MoE-Adapters~\cite{yu2024boosting} allocates expert adapters, while PROOF~\cite{zhou2025learning} uses task-specific projections and cross-modal fusion. BOFA~\cite{li2026bofa} adapts CLIP's bridge layer through orthogonal low-rank fusion and combines visual and textual prototypes. ENGINE~\cite{zhou2025external} injects augmented visual information and GPT-generated descriptions into the two branches in parallel, whereas MG-CLIP~\cite{huang2025mind} preserves and compensates for the modality gap. Other methods incorporate language-guided semantics or regularize cross-modal
alignment~\cite{yu2025language,ni,chen2025preserving,lu2025continual,sun2026pace},
encode class hierarchies in hyperbolic space~\cite{hu2026hasten}, or anchor
and aggregate class attributes~\cite{xie2026area}.

\section{Preliminaries}
\label{sec:pre}

Class-incremental learning (CIL) aims to learn a unified classifier over all
seen classes from a sequence of tasks~\cite{rebuffi2017icarl}. We denote the
training sequence by
$\{\mathcal{D}^{1},\mathcal{D}^{2},\ldots,\mathcal{D}^{B}\}$, where
$\mathcal{D}^{b}=\{(x_i^{b},y_i^{b})\}_{i=1}^{n_b}$ is the training set of
task $b$, with $x_i^{b}\in\mathcal{X}$ and
$y_i^{b}\in\mathcal{Y}_{b}$. The label spaces are disjoint, \ie,
$\mathcal{Y}_{b}\cap\mathcal{Y}_{b'}=\varnothing$ for $b\neq b'$.

We follow the exemplar-free setting, where only the current training set
$\mathcal{D}^{b}$ is available when learning task $b$. Afterward, the model
must recognize all classes in
$\mathcal{Y}_{\leq b}=\bigcup_{k=1}^{b}\mathcal{Y}_{k}$
without access to the task identity. Formally, the objective is to learn
$f_b:\mathcal{X}\rightarrow\mathcal{Y}_{\leq b}$ by minimizing the expected
classification error over all seen tasks:
\begin{equation}
f_b^{*}
=
\argmin_{f\in\mathcal{H}}
\mathbb{E}_{(x,y)\sim\mathbb{P}_{\leq b}}
\left[
\mathbb{I}\bigl(y\neq f(x)\bigr)
\right],
\label{eq:cil_objective}
\end{equation}
where $\mathcal{H}$ is the hypothesis space,
$\mathbb{I}(\cdot)$ is the indicator function, and
$\mathbb{P}_{\leq b}$ denotes the data distribution of all seen tasks. We follow the common CLIP-based CIL setting
~\cite{huang2024class,yu2024boosting} using a pretrained CLIP model
~\cite{radford2021learning}. CLIP employs a visual encoder
$g_v:\mathcal{X}\rightarrow\mathbb{R}^{d}$ and a text encoder
$g_t:\mathcal{W}\rightarrow\mathbb{R}^{d}$ to map images and token sequences
into a shared embedding space. Both encoders remain frozen during continual
adaptation.

Given an image $x$, we denote its visual embedding by
$\mathbf{z}=g_v(x)$. For each seen class
$c\in\mathcal{Y}_{\leq b}$, its class name is inserted into a template such
as ``a photo of a \texttt{[CLASS]}'' to construct $w_c\in\mathcal{W}$, with
textual embedding $\mathbf{t}_c=g_t(w_c)$. We compute the classification probability as follows:
\begin{equation}
p(y=c\mid x)
=
\frac{
\exp\left(\cos\left(\mathbf{z},\mathbf{t}_c\right)/\tau\right)
}{
\sum_{c'\in\mathcal{Y}_{\leq b}}
\exp\left(\cos\left(\mathbf{z},\mathbf{t}_{c'}\right)/\tau\right)
},
\label{eq:clip_prob}
\end{equation}
where $\tau$ sets the softmax temperature and $\cos(\cdot,\cdot)$ measures
cosine similarity between image and text embeddings.

\subsection{Baselines in CLIP-Based CIL}
In CLIP-based CIL, two representative strategies
~\cite{huang2024class,zhou2025external} are commonly used to adapt
the visual and textual branches.

\noindent\textbf{Single-branch adaptation.}
Several methods adapt only one CLIP branch while keeping the other frozen
~\cite{huang2024class,wang2023attriclip}. Meanwhile, the pretrained knowledge
preserved in the frozen branch provides beneficial guidance for the adaptation
of the trainable branch. For example, RAPF~\cite{huang2024class}
keeps the textual branch fixed and introduces a trainable adapter
$\mathcal{A}^{b}$ into the visual branch. Given an image $x$, we obtain its adapted visual embedding at task \(b\) as follows:
\begin{equation}
\mathbf{z}_{\mathrm{RAPF}}^{b}(x)
=
\mathcal{A}^{b}\!\left(g_v(x)\right),
\label{eq:rapf_single_branch}
\end{equation}
where $g_v$ is the frozen visual encoder and $\mathcal{A}^{b}$ is the visual
adapter updated during continual learning. The fixed textual embeddings are
used to guide the optimization of this adapter. By replacing the original
visual embedding $\mathbf{z}$ in Eq.~\eqref{eq:clip_prob} with
$\mathbf{z}_{\mathrm{RAPF}}^{b}(x)$, RAPF encodes task-specific knowledge
into the visual adapter under the guidance of fixed textual class relations,
while keeping the textual representations unchanged.

\noindent\textbf{Dual-branch adaptation.}
Some methods introduce trainable modules into both CLIP branches
~\cite{zhou2025external}. ENGINE~\cite{zhou2025external}, for example,
injects external knowledge through separate branch-specific objectives.
Let $w_c$ be a class template and $d_c$ its generated description. Given an
image $x$ and its augmented view $\mathcal{T}(x)$, the branch-specific
injection losses take the following form:
\begin{equation}
\begin{aligned}
\mathcal{L}_{t}
&=
-\operatorname{Sim}\!\left(
\mathcal{U}_{t}\!\left(g_t(w_c)\right),
g_t(d_c)
\right), \\
\mathcal{L}_{v}
&=
-\operatorname{Sim}\!\left(
\mathcal{U}_{v}\!\left(g_v(x)\right),
g_v\!\left(\mathcal{T}(x)\right)
\right).
\end{aligned}
\label{eq:engine_separate_injection}
\end{equation}
By replacing the original visual and textual embeddings
$\mathbf{z}$ and $\mathbf{t}_c$ in Eq.~\eqref{eq:clip_prob} with
$\mathcal{U}_{v}\!\left(g_v(x)\right)$ and
$\mathcal{U}_{t}\!\left(g_t(w_c)\right)$, respectively,
ENGINE incorporates the external knowledge learned by the visual and textual
injection units into continual classification across the evolving class sequence.

\noindent\textbf{Discussion.} 
The two paradigms adapt CLIP to downstream tasks in different ways.
Single-branch adaptation updates one modality under the guidance of the frozen
counterpart. However, the frozen branch cannot respond to the evolving
representation of the trainable branch, making it difficult to reconcile the
distributional discrepancy between the two modalities. In contrast,
dual-branch adaptation allows both modalities to evolve, but separate
branch-specific objectives may shift their representations in incompatible
directions without accounting for their distinct characteristics.
Therefore, an ideal strategy should coordinate modality-specific updates
across both branches, accommodating their distinct distributions while
preserving cross-modal alignment.

\section{Bidirectional Adaptation}
\label{sec:method}
We propose \name, a bidirectional collaboration framework for vision and text. \name uses visual information to enrich the textual embeddings. The adapted textual representations are further used to adjust the visual feature distribution. To preserve this collaboration during continual learning, we apply gradient projection to restrict updates of the shared mappings to the orthogonal complement of retained historical input subspaces. This reduces interference with previously learned responses and mitigates forgetting.

\begin{figure*}[t]
\centering
\includegraphics[width=\textwidth]{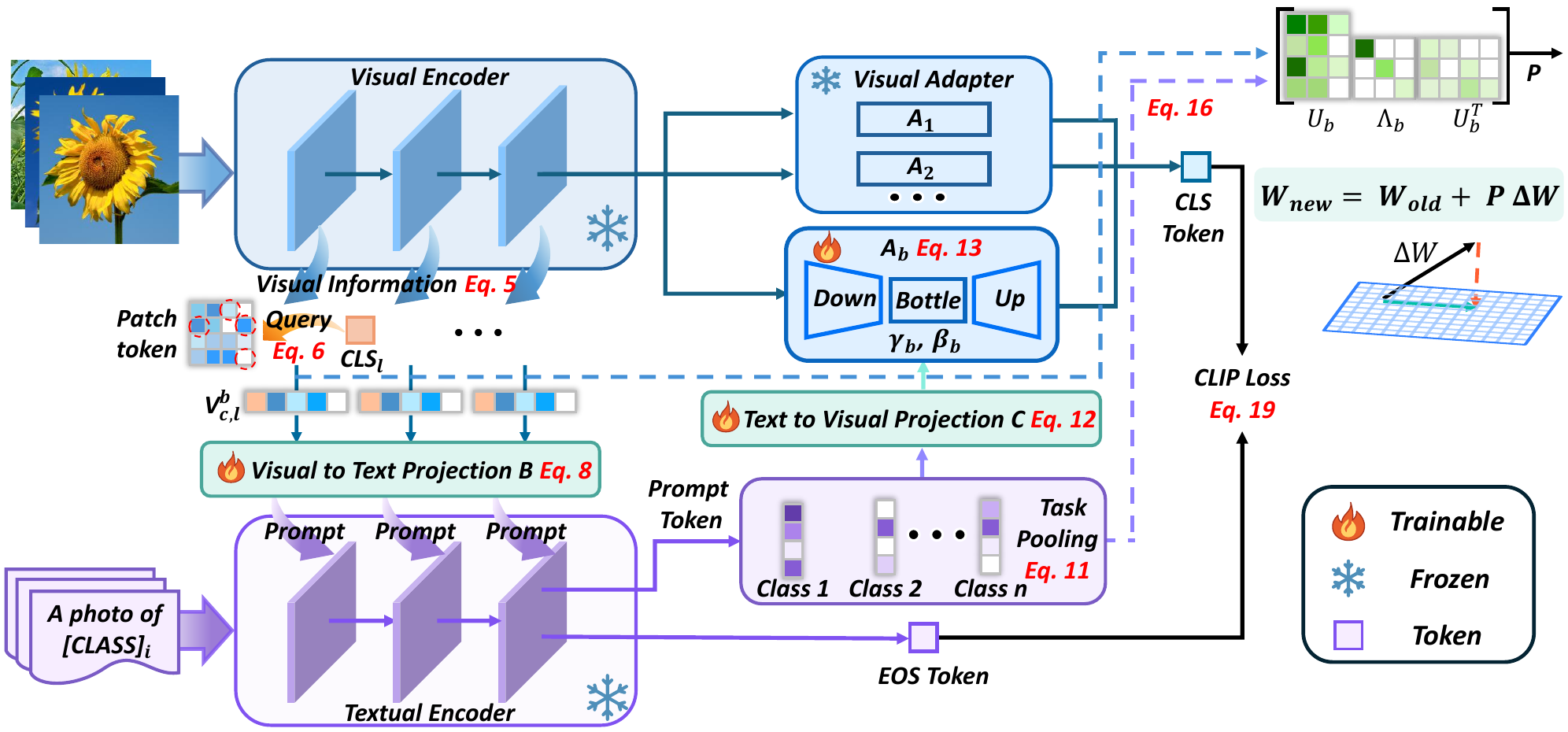}
\caption{Overview of \name. V2T enriches textual inputs with class-specific visual information, and T2V uses the textual response to adjust the visual embedding distribution. This bidirectional path exchanges intermediate information while gradient projection preserves the responses of B and C on retained historical input subspaces.}
\label{fig:method_overview}
\end{figure*}

\subsection{Vision to Text Enrichment} \label{subsec:v2t}

We use visual information to enrich the textual input and term this
interaction Vision to Text Enrichment, or V2T. Visual blocks at different
depths encode information at different semantic
levels~\cite{jiang2023clipdino,li2024cascadeclip}. In particular, deeper
visual blocks tend to capture more abstract and category-relevant information.
We therefore extract one \texttt{[CLS]} token and $M-1$ informative patch
tokens from each selected visual block, where $M$ counts all visual prompt
tokens used for textual enrichment.

For training image $x_i^b$, let $\mathbf{h}_{i,l,0}^{b}\in\mathbb{R}^{d_h}$
be the \texttt{[CLS]} token from visual block $l$, and let
$\{\mathbf{h}_{i,l,j}^{b}\}_{j=1}^{N_p}$ be its $N_p$ patch tokens. We
average the \texttt{[CLS]}-to-patch self-attention weights over the $H$
attention heads to score patch $j$:
\begin{equation}
s_{i,l,j}^{b}
=
\frac{1}{H}
\sum_{h=1}^{H}
a_{i,l,h}^{b}(0,j),
\qquad
j\in\{1,\ldots,N_p\},
\label{eq:patch_attention_score}
\end{equation}
where \(a_{i,l,h}^{b}(0,j)\) denotes the attention weight from the \texttt{[CLS]} token to patch \(j\) in attention head \(h\) of visual block \(l\).

We then take the top $M-1$ patch indices in rank order:
\begin{equation}
\bigl(
\pi_{i,l}^{b}(1),\ldots,\pi_{i,l}^{b}(M-1)
\bigr)
=
\operatorname{TopK}_{j}
\bigl(s_{i,l,j}^{b},M-1\bigr).
\label{eq:patch_token_selection}
\end{equation}
Here, $\pi_{i,l}^{b}(m)$ is the patch index at rank $m$. We rank patches
using the attention weights within block $l$ and take the selected tokens
from its output.

Let $N_c^b$ denote the number of training images of class $c$ in task $b$.
We average the \texttt{[CLS]} tokens and the selected patch tokens separately
at each rank:
\begin{equation}
\begin{aligned}
\mathbf{v}_{c,l,0}^{b}
&=
\frac{1}{N_c^b}
\sum_{i:y_i^b=c}
\mathbf{h}_{i,l,0}^{b},\\
\mathbf{v}_{c,l,m}^{b}
&=
\frac{1}{N_c^b}
\sum_{i:y_i^b=c}
\mathbf{h}_{i,l,\pi_{i,l}^{b}(m)}^{b},
\quad
m=1,\ldots,M-1.
\end{aligned}
\label{eq:class_visual_token_aggregation}
\end{equation}
Stacking these class-level tokens gives the visual prompt
$\mathbf{V}_{c,l}^{b}
=[\mathbf{v}_{c,l,0}^{b};\ldots;\mathbf{v}_{c,l,M-1}^{b}]
\in\mathbb{R}^{M\times d_h}$. This rank-wise aggregation suppresses
image-specific variation while retaining one global token and $M-1$ local
tokens for every selected layer of the visual encoder.

Since the visual and textual branches of CLIP differ in both modality and
feature dimensionality, the extracted visual information cannot be directly
inserted into the text encoder. We therefore learn a shared projection matrix
$\mathbf{B}\in\mathbb{R}^{d_h\times d_t}$ to map the visual information into
the textual token space. The projection matrix $\mathbf{B}$ is continually
updated across tasks and initialized from CLIP's visual projection to inherit
its pretrained cross-modal knowledge. We obtain the projected visual prompts
from every block as follows:
\begin{equation}
\mathbf{Q}_{c,l}^{b}
=
\mathbf{V}_{c,l}^{b}\mathbf{B},
\label{eq:v2t_projection}
\end{equation}
where $\mathbf{Q}_{c,l}^{b}\in\mathbb{R}^{M\times d_t}$ denotes the
projected visual information of class $c$ from visual block $l$ in task $b$.

Let the ordered set of selected blocks be
$\mathcal{L}=(l_1,\ldots,l_L)$, where $L=|\mathcal{L}|$. Rather than treating
the block-wise matrices as direct encoder inputs, we concatenate and vectorize
them:
\begin{equation}
\mathbf{q}_{c}^{b}
=
\operatorname{vec}
\left(
\left[
\mathbf{Q}_{c,l_1}^{b};
\ldots;
\mathbf{Q}_{c,l_L}^{b}
\right]
\right)
\in
\mathbb{R}^{LMd_t}.
\label{eq:flattened_visual_prompt}
\end{equation}
Here, \(\operatorname{vec}(\cdot)\) denotes row-wise vectorization, which preserves the ordering of prompt tokens across blocks.

During encoding, $\mathbf{q}_{c}^{b}$ is partitioned into
consecutive segments of length $Md_t$, each reshaped into
$M$ prompt tokens and inserted into the corresponding
text encoder block. We then compute the textual embedding of class \(c\) as follows:
\begin{equation}
\tilde{\mathbf{t}}_{c}^{b}
=
g_t\left(w_c;\mathbf{q}_{c}^{b}\right),
\label{eq:enriched_text_embedding}
\end{equation}
where $w_c$ is the textual input constructed from the
class name and template.
Before image--text matching, we normalize the enriched
representation as
$\mathbf{t}_{c}^{b}
=\tilde{\mathbf{t}}_{c}^{b}/\|\tilde{\mathbf{t}}_{c}^{b}\|_2$.

\begin{figure*}[t]
    \centering
    \captionsetup[subfigure]{font=normalsize}
    \begin{subfigure}[t]{0.325\textwidth}
        \centering
        \includegraphics[width=\linewidth]{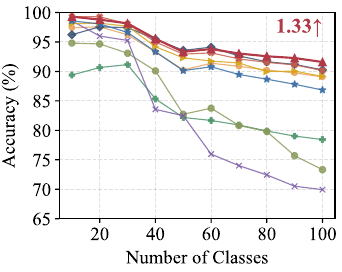}
        \caption{Cars B0 Inc10}
    \end{subfigure}
    \hfill
    \begin{subfigure}[t]{0.325\textwidth}
        \centering
        \includegraphics[width=\linewidth]{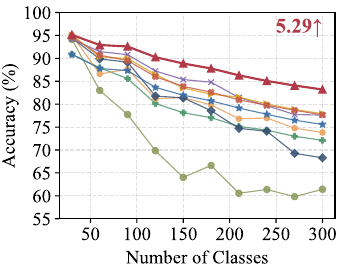}
        \caption{SUN B0 Inc30}
    \end{subfigure}
    \hfill
    \begin{subfigure}[t]{0.325\textwidth}
        \centering
        \includegraphics[width=\linewidth]{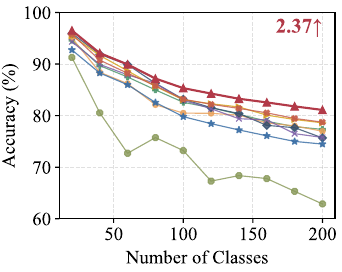}
        \caption{ImageNet-R B0 Inc20}
    \end{subfigure}
    \par
    \includegraphics[width=\linewidth]{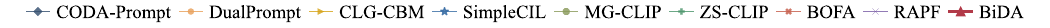}
    \caption{Incremental accuracy under the B0 setting. Red labels show BiDA's final accuracy gain, in percentage points, over the best baseline shown in each panel. All methods utilize the same CLIP pre-trained weight.}
    \label{fig:incremental_curves}
\end{figure*}

\subsection{Text to Vision Adjustment}
\label{subsec:t2v}
For each task $b$, we add a bottleneck adapter
$\mathcal{A}_b$~\cite{houlsby2019parameter} to adjust the frozen CLIP image
embedding. From the same text forward pass as V2T, we read the hidden state
after the last text block and final layer normalization at the prompt slot
occupied by the injected visual \texttt{[CLS]}. This state, denoted by
$\mathbf{e}_c^b\in\mathbb{R}^{d_t}$, combines the class text preceding the
slot with the global visual information in that slot.

We use one template in training and average each class response over
templates in evaluation. All classes in $\mathcal{Y}_b$ share one adapter,
so we pool their responses with a uniform mean:
\begin{equation}
\mathbf{e}_{\star}^{b}
=
\frac{1}{|\mathcal{Y}_{b}|}
\sum_{c\in\mathcal{Y}_{b}}\mathbf{e}_{c}^{b},
\label{eq:task_textual_response}
\end{equation}
where $\mathbf{e}_{\star}^{b}$ summarizes enriched textual information for
current-task visual adjustment within the adapter.

Since $\mathbf{e}_{\star}^{b}$ lies in the textual hidden space, it cannot
be directly applied to the bottleneck representation of $\mathcal{A}_b$.
We therefore learn a projection matrix
$\mathbf{C}\in\mathbb{R}^{d_t\times 2r}$, shared across tasks, to generate
scaling and bias parameters:
\begin{equation}
\begin{aligned}
\lbrack\mathbf{u}_b;\mathbf{v}_b\rbrack &= \mathbf{C}^{\top}\mathbf{e}_{\star}^{b},\\
\boldsymbol{\gamma}_b &= \mathbf{1}+s_m\tanh(\mathbf{u}_b),\\
\boldsymbol{\beta}_b &= s_m\tanh(\mathbf{v}_b).
\end{aligned}
\label{eq:textual_modulation}
\end{equation}
Here, \(r\) denotes the bottleneck dimension, and \(s_m\) controls the magnitude of the scaling and bias adjustments.

For an image embedding $\mathbf{z}=g_v(x)$, we apply the scaling and bias parameters to adjust the bottleneck activation:
\begin{equation}
\begin{aligned}
\mathbf{h}_b &= \operatorname{GELU}\bigl(\operatorname{Down}_b(\mathbf{z})\bigr),\\
\mathcal{A}_b(\mathbf{z}) &=
\operatorname{Up}_b\bigl(\boldsymbol{\gamma}_b\odot\mathbf{h}_b+
\boldsymbol{\beta}_b\bigr).
\end{aligned}
\label{eq:visual_adjustment}
\end{equation}
Here, $\operatorname{Down}_b$ and $\operatorname{Up}_b$ are affine projections
between $d$ and $r$ dimensions, GELU is the activation~\cite{hendrycks2016gelu},
and $\odot$ denotes elementwise multiplication. 

We freeze each adapter's weights after training on its corresponding task. At each training step, we
compute the current task's scaling and bias vectors and reuse earlier tasks' 
cached vectors. At the end of each task, we refresh these caches with the training template,
using the retained visual token means and the updated $\mathbf{B}$ and
$\mathbf{C}$. Evaluation recomputes these vectors with the evaluation
templates without writing to the training caches. For each image, we sum
the outputs of all learned adapters:
\begin{equation}
\tilde{\mathbf{z}}^{b}
=
\vphantom{\sum_{k=1}^{b}}\sum\nolimits_{k=1}^{b}\mathcal{A}_{k}\left(\mathbf{z}\right).
\label{eq:visual_adjustment_aggregation}
\end{equation}
We normalize $\tilde{\mathbf{z}}^{b}$ and match it with the text prototypes
of all seen classes, so prediction requires no task identity.

\subsection{Gradient Projection for Shared Mappings}
\label{subsec:gradient_projection}

Updates to the shared mappings $\mathbf{B}$ and $\mathbf{C}$ can alter their
responses to historical inputs. Inspired by Gradient Projection
Memory~\cite{saha2021gradient}, we restrict the updates to directions with
low historical input energy.

For either mapping $\mathbf{W}\in\{\mathbf{B},\mathbf{C}\}$, let $\mathbf{X}_b$
contain one input per row from task $b$. For $\mathbf{B}$ these inputs are
all retained class-level visual tokens from the selected blocks. For
$\mathbf{C}$ each task contributes one task-level text response recorded at
the end of training. We then update the uncentered second moment:
\begin{equation}
\mathbf{S}_{b}
=
\frac{\alpha_{b-1}\mathbf{S}_{b-1}+\mathbf{X}_b^\top\mathbf{X}_b}{\alpha_b},
\quad
\alpha_b=\alpha_{b-1}+N_b.
\label{eq:second_moment_update}
\end{equation}
Here, \(N_b\) is the number of rows in \(\mathbf X_b\), and \(\alpha_b\) is the cumulative number of inputs through task \(b\).

We then perform the eigendecomposition of the accumulated moment matrix as follows:
\begin{equation}
\mathbf{S}_b=\mathbf{U}_b\boldsymbol{\Lambda}_b\mathbf{U}_b^\top,
\qquad
\lambda_{b,1}\geq\cdots\geq\lambda_{b,d_{\mathrm{in}}}.
\label{eq:historical_eigendecomposition}
\end{equation}
Here, $\boldsymbol{\Lambda}_b$ holds the eigenvalues. We choose the smallest
rank $r_b$ that meets the retained-energy threshold:
\begin{equation}
\frac{\sum_{i=1}^{r_b}\lambda_{b,i}}
     {\sum_{i=1}^{d_{\mathrm{in}}}\lambda_{b,i}}
\geq\epsilon.
\label{eq:energy_threshold}
\end{equation}

Let $\mathbf{U}_{b,r}$ contain the first $r_b$ columns of $\mathbf{U}_b$,
which span the retained input subspace.

During task $b+1$, let $\Delta\mathbf{W}_{\mathrm{opt}}$ be the parameter
increment proposed by the optimizer. We remove its component along the
retained input directions at each step:
\begin{equation}
\Delta\mathbf{W}_{\mathrm{proj}}
=
\Delta\mathbf{W}_{\mathrm{opt}}
-
\mathbf{U}_{b,r}\bigl(\mathbf{U}_{b,r}^{\top}\Delta\mathbf{W}_{\mathrm{opt}}\bigr).
\label{eq:gradient_projection}
\end{equation}
We then update $\mathbf{W}\leftarrow\mathbf{W}+\Delta\mathbf{W}_{\mathrm{proj}}$.
Since the columns of $\mathbf{U}_{b,r}$ are orthonormal,
$\mathbf{U}_{b,r}^{\top}\Delta\mathbf{W}_{\mathrm{proj}}=\mathbf{0}$.
Thus the change in response to any input $\mathbf{h}$ in the retained
subspace is $\mathbf{h}^{\top}\Delta\mathbf{W}_{\mathrm{proj}}=\mathbf{0}$.
The projection uses only products with the retained basis and requires no
eigenvalue inversion.

\subsection{Training Objective}

At each stage, we freeze both CLIP encoders and all earlier adapters and
train only the current adapter and the shared mappings $\mathbf{B}$ and
$\mathbf{C}$. Using the frozen CLIP logit scale from Eq.~\eqref{eq:clip_prob},
we minimize the following loss:
\begin{equation}
\mathcal{L}_{\mathrm{CLIP}}
=\tfrac{1}{2}\bigl(\mathcal{L}_{\mathrm{i2t}}+\mathcal{L}_{\mathrm{t2i}}\bigr),
\label{eq:clip_loss}
\end{equation}
where $\mathcal{L}_{\mathrm{i2t}}$ and $\mathcal{L}_{\mathrm{t2i}}$ are the
image-to-text and text-to-image cross-entropies. The latter averages over
classes present in the batch, with uniform targets over same-class samples.
We project the updates to $\mathbf{B}$ and $\mathbf{C}$ using
Eq.~\eqref{eq:gradient_projection}.
To further mitigate forgetting, we replay pseudo-features sampled from retained
class statistics~\cite{Zhu_2021_CVPRb,li2025addressing} in every epoch.
We also use such statistics of the enhanced visual features to build
an auxiliary classifier that further refines predictions~\cite{zhou2023revisiting,mcdonnell2023ranpac}.

\section{Experiments}
We evaluate overall recognition, the two cross-conditioning directions, retention behavior, parameter efficiency, and robustness through benchmark comparisons, incremental curves, ablations, and qualitative cross-modal visualization.

\begin{table*}[!t]
	\centering
	{\small
	\setlength{\tabcolsep}{2pt}
	\newcommand{\benchmarkgap}{\hspace{8pt}}
	\begin{tabular*}{\textwidth}{@{\extracolsep{\fill}}l
		*{4}{c}@{\benchmarkgap}*{4}{c}@{\benchmarkgap}*{4}{c}@{}}
		\toprule
		\multicolumn{1}{@{}c}{\multirow{3}{*}{Method}}
		& \multicolumn{4}{c@{\benchmarkgap}}{Aircraft}
		& \multicolumn{4}{@{}c@{\benchmarkgap}}{CIFAR100}
		& \multicolumn{4}{@{}c@{}}{Cars} \\
		& \multicolumn{2}{c}{B0 Inc10} & \multicolumn{2}{c@{\benchmarkgap}}{B50 Inc10}
		& \multicolumn{2}{@{}c}{B0 Inc10} & \multicolumn{2}{c@{\benchmarkgap}}{B50 Inc10}
		& \multicolumn{2}{@{}c}{B0 Inc10} & \multicolumn{2}{c@{}}{B50 Inc10} \\
		& $\bar{\mathcal{A}}$ & $\mathcal{A}_B$ & $\bar{\mathcal{A}}$ & $\mathcal{A}_B$
		& $\bar{\mathcal{A}}$ & $\mathcal{A}_B$ & $\bar{\mathcal{A}}$ & $\mathcal{A}_B$
		& $\bar{\mathcal{A}}$ & $\mathcal{A}_B$ & $\bar{\mathcal{A}}$ & $\mathcal{A}_B$ \\
		\midrule
		ZS-CLIP~\cite{radford2021learning} & 26.98 & 18.48 & 22.37 & 18.48 & 81.80 & 71.38 & 76.48 & 71.38 & 83.87 & 78.44 & 80.36 & 78.44 \\
		SimpleCIL~\cite{zhou2023revisiting} & 59.24 & 48.09 & 53.05 & 48.09 & 84.15 & 76.63 & 80.20 & 76.63 & 92.04 & 86.85 & 88.96 & 86.85 \\
		DualPrompt~\cite{wang2022dualprompt} & 61.17 & 55.72 & 55.72 & 48.27 & 84.05 & 77.51 & 82.29 & 77.99 & 92.61 & 89.07 & 90.70 & 88.73 \\
		CODA-Prompt~\cite{smith2023coda} & 68.36 & 60.52 & 64.81 & 60.61 & 86.85 & 77.72 & 83.78 & 78.96 & 94.01 & 90.27 & 92.20 & 90.40 \\
		CLG-CBM~\cite{yu2025language} & 66.02 & 55.60 & 59.26 & 54.55 & 86.99 & 80.14 & 83.48 & 80.04 & 93.28 & 89.15 & 90.12 & 88.17 \\
		PROOF~\cite{zhou2025learning} & 63.82 & 56.14 & 59.48 & 57.10 & 86.77 & 79.11 & 83.33 & 79.73 & 90.95 & 86.51 & 88.00 & 85.58 \\
		RAPF~\cite{huang2024class} & 43.79 & 23.07 & 39.52 & 26.61 & 87.52 & 80.88 & 84.59 & 81.04 & 81.88 & 69.94 & 77.67 & 67.44 \\
		BOFA~\cite{li2026bofa} & 70.82 & 60.52 & 65.81 & 61.18 & 85.94 & 79.05 & 83.09 & 79.39 & 94.26 & 90.15 & 92.16 & 90.57 \\
		MG-CLIP~\cite{huang2025mind} & 42.51 & 25.11 & 31.29 & 22.89 & 76.92 & 65.41 & 73.39 & 59.00 & 84.88 & 73.32 & 80.90 & 73.47 \\
		ENGINE~\cite{zhou2025external} & 70.29 & 58.81 & 65.19 & 59.26 & 86.05 & 79.46 & 83.04 & 79.56 & 94.30 & 90.23 & 92.06 & 90.57 \\
		\midrule
		\textbf{\name} & \textbf{73.76} & \textbf{65.47} & \textbf{68.49} & \textbf{65.41} & \textbf{90.76} & \textbf{85.27} & \textbf{87.85} & \textbf{85.21} & \textbf{94.84} & \textbf{91.60} & \textbf{92.42} & \textbf{91.55} \\
		\midrule[\heavyrulewidth]
		\multicolumn{1}{@{}c}{\multirow{3}{*}{Method}}
		& \multicolumn{4}{c@{\benchmarkgap}}{ImageNet-R}
		& \multicolumn{4}{@{}c@{\benchmarkgap}}{CUB}
		& \multicolumn{4}{@{}c@{}}{UCF} \\
		& \multicolumn{2}{c}{B0 Inc20} & \multicolumn{2}{c@{\benchmarkgap}}{B100 Inc20}
		& \multicolumn{2}{@{}c}{B0 Inc20} & \multicolumn{2}{c@{\benchmarkgap}}{B100 Inc20}
		& \multicolumn{2}{@{}c}{B0 Inc10} & \multicolumn{2}{c@{}}{B50 Inc10} \\
		& $\bar{\mathcal{A}}$ & $\mathcal{A}_B$ & $\bar{\mathcal{A}}$ & $\mathcal{A}_B$
		& $\bar{\mathcal{A}}$ & $\mathcal{A}_B$ & $\bar{\mathcal{A}}$ & $\mathcal{A}_B$
		& $\bar{\mathcal{A}}$ & $\mathcal{A}_B$ & $\bar{\mathcal{A}}$ & $\mathcal{A}_B$ \\
		\midrule
		ZS-CLIP~\cite{radford2021learning} & 83.53 & 77.33 & 79.75 & 77.33 & 75.47 & 63.72 & 69.06 & 63.72 & 75.95 & 67.87 & 71.77 & 67.87 \\
		SimpleCIL~\cite{zhou2023revisiting} & 81.06 & 74.48 & 76.84 & 74.48 & 83.81 & 77.52 & 79.75 & 77.52 & 90.44 & 85.68 & 88.12 & 85.68 \\
		DualPrompt~\cite{wang2022dualprompt} & 82.64 & 76.97 & 80.58 & 76.82 & 85.80 & 78.48 & 82.78 & 78.81 & 94.43 & 90.60 & 94.21 & 90.75 \\
		CODA-Prompt~\cite{smith2023coda} & 84.06 & 75.68 & 80.99 & 75.95 & 85.36 & 76.87 & 82.06 & 76.51 & 96.19 & 91.82 & 94.58 & 91.51 \\
		CLG-CBM~\cite{yu2025language} & 84.65 & 78.60 & 81.43 & 77.92 & 84.84 & 79.24 & 76.60 & 77.48 & 94.94 & 91.63 & 93.88 & 90.87 \\
		PROOF~\cite{zhou2025learning} & 83.84 & 78.40 & 81.20 & 78.92 & 82.42 & 77.64 & 79.21 & 76.37 & 94.59 & 91.10 & 93.56 & 91.32 \\
		RAPF~\cite{huang2024class} & 83.36 & 75.77 & 79.60 & 76.23 & 68.27 & 51.59 & 60.24 & 47.10 & 90.41 & 80.86 & 88.05 & 79.54 \\
		BOFA~\cite{li2026bofa} & 84.61 & 78.73 & 81.76 & 79.15 & 86.67 & 80.62 & 83.10 & 80.62 & 93.20 & 88.71 & 92.66 & 89.39 \\
		MG-CLIP~\cite{huang2025mind} & 72.52 & 62.87 & 68.15 & 61.73 & 60.48 & 48.24 & 62.52 & 55.85 & 80.13 & 68.66 & 74.69 & 63.89 \\
		ENGINE~\cite{zhou2025external} & 84.60 & 78.75 & 81.22 & 78.88 & 86.59 & 80.53 & 82.98 & 80.36 & 93.19 & 88.71 & 92.54 & 89.50 \\
		\midrule
		\textbf{\name} & \textbf{86.41} & \textbf{81.10} & \textbf{83.12} & \textbf{81.08} & \textbf{88.18} & \textbf{82.49} & \textbf{84.59} & \textbf{82.10} & \textbf{98.98} & \textbf{98.29} & \textbf{98.86} & \textbf{98.52} \\
		\midrule[\heavyrulewidth]
		\multicolumn{1}{@{}c}{\multirow{3}{*}{Method}}
		& \multicolumn{4}{c@{\benchmarkgap}}{SUN}
		& \multicolumn{4}{@{}c@{\benchmarkgap}}{Food}
		& \multicolumn{4}{@{}c@{}}{ObjectNet} \\
		& \multicolumn{2}{c}{B0 Inc30} & \multicolumn{2}{c@{\benchmarkgap}}{B150 Inc30}
		& \multicolumn{2}{@{}c}{B0 Inc10} & \multicolumn{2}{c@{\benchmarkgap}}{B50 Inc10}
		& \multicolumn{2}{@{}c}{B0 Inc20} & \multicolumn{2}{c@{}}{B100 Inc20} \\
		& $\bar{\mathcal{A}}$ & $\mathcal{A}_B$ & $\bar{\mathcal{A}}$ & $\mathcal{A}_B$
		& $\bar{\mathcal{A}}$ & $\mathcal{A}_B$ & $\bar{\mathcal{A}}$ & $\mathcal{A}_B$
		& $\bar{\mathcal{A}}$ & $\mathcal{A}_B$ & $\bar{\mathcal{A}}$ & $\mathcal{A}_B$ \\
		\midrule
		ZS-CLIP~\cite{radford2021learning} & 79.43 & 72.11 & 74.96 & 72.11 & 87.87 & 81.99 & 84.79 & 81.99 & 38.40 & 26.42 & 31.09 & 26.42 \\
		SimpleCIL~\cite{zhou2023revisiting} & 82.13 & 75.58 & 78.62 & 75.58 & 87.89 & 81.65 & 84.73 & 81.65 & 52.06 & 40.13 & 45.11 & 40.13 \\
		DualPrompt~\cite{wang2022dualprompt} & 81.41 & 73.82 & 80.11 & 75.39 & 82.73 & 75.09 & 81.49 & 75.70 & 60.50 & \textbf{48.91} & 55.95 & 46.27 \\
		CODA-Prompt~\cite{smith2023coda} & 80.16 & 68.30 & 76.98 & 69.38 & 85.38 & 75.39 & 82.21 & 75.49 & \textbf{63.45} & 46.18 & \textbf{56.85} & 46.24 \\
		CLG-CBM~\cite{yu2025language} & 84.59 & 77.91 & 81.84 & 78.49 & 89.04 & 83.05 & 86.63 & 83.22 & 58.35 & 44.52 & 49.81 & 43.63 \\
		PROOF~\cite{zhou2025learning} & 83.89 & 77.25 & 80.16 & 76.54 & 90.04 & 84.73 & 87.52 & 84.74 & 56.08 & 43.69 & 48.90 & 42.62 \\
		RAPF~\cite{huang2024class} & 85.03 & 77.62 & 81.43 & 78.01 & 90.26 & 85.05 & 87.87 & 84.83 & 54.25 & 36.07 & 45.80 & 35.26 \\
		BOFA~\cite{li2026bofa} & 84.45 & 77.67 & 81.51 & 78.06 & 88.14 & 82.07 & 85.93 & 82.84 & 59.34 & 47.16 & 52.15 & \textbf{47.04} \\
		MG-CLIP~\cite{huang2025mind} & 69.86 & 61.43 & 70.11 & 63.03 & 78.02 & 68.96 & 73.76 & 62.61 & 52.31 & 38.20 & 42.42 & 31.37 \\
		ENGINE~\cite{zhou2025external} & 84.24 & 77.42 & 80.86 & 77.63 & 88.36 & 82.47 & 85.90 & 82.81 & 59.44 & 46.92 & 52.29 & 46.95 \\
		\midrule
		\textbf{\name} & \textbf{88.61} & \textbf{83.20} & \textbf{85.83} & \textbf{83.16} & \textbf{92.10} & \textbf{87.65} & \textbf{89.86} & \textbf{87.67} & 60.98 & 48.70 & 52.13 & 46.70 \\
		\bottomrule
	\end{tabular*}
	}
	\caption{Average incremental ($\bar{\mathcal{A}}$) and final ($\mathcal{A}_B$) accuracy (\%). Bold marks column maxima.}
	\label{tab:benchmark}
\end{table*}

\subsection{Implementation Details}

\noindent\textbf{Datasets.}
We follow the class subsets used by BOFA~\cite{li2026bofa}. We use 100 classes each from CIFAR100~\cite{krizhevsky2009learning}, Aircraft~\cite{maji2013fine}, Cars~\cite{krause20133d}, Food101~\cite{bossard2014food}, and UCF101~\cite{soomro2012ucf101}. We use 200 classes each from CUB200~\cite{WahCUB2002011}, ObjectNet~\cite{barbu2019objectnet}, and ImageNet-R~\cite{hendrycks2021many}, and 300 classes from SUN397~\cite{xiao2010sun}.

\noindent\textbf{Dataset split.}
We construct the CIL tasks under the widely adopted \textbf{B-$m$ Inc-$n$} protocol~\cite{rebuffi2017icarl,wang2022learning}, where $m$ and $n$ denote the numbers of classes in the initial session and each subsequent incremental session, respectively. For a fair comparison, we randomly shuffle the class order with a fixed seed of 1993~\cite{rebuffi2017icarl} and use the same order for all evaluated methods.

\noindent\textbf{Comparison methods.}
In the experiments, we compare \name with ZS-CLIP~\cite{radford2021learning},
SimpleCIL~\cite{zhou2023revisiting}, visual prompting
methods such as DualPrompt~\cite{wang2022dualprompt}
and CODA-Prompt~\cite{smith2023coda}, and other
state-of-the-art methods, including
CLG-CBM~\cite{yu2025language}, PROOF~\cite{zhou2025learning},
RAPF~\cite{huang2024class}, BOFA~\cite{li2026bofa},
MG-CLIP~\cite{huang2025mind}, and ENGINE~\cite{zhou2025external}.

\noindent\textbf{Training details.}
All experiments use PyTorch~\cite{paszke2019pytorch} and C3Box~\cite{sun2026c3box} on a single NVIDIA RTX 4090. Following C3Box~\cite{sun2026c3box}, we use the same data splits and the same CLIP ViT-B/16 backbone pretrained on LAION-400M~\cite{schuhmann2021laion} for all methods.
All trainable methods use Adam~\cite{kingma2015adam} with an initial learning rate of 0.001 and a weight decay of $0.05$. We train \name for 10 epochs per stage with a batch size of 64. We use $M=5$ and $\epsilon=0.95$ by default.

\noindent\textbf{Evaluation metrics.}
Following the common CIL protocol~\cite{sun2026c3box,li2026bofa}, we report final accuracy $\mathcal{A}_B$ and average incremental accuracy $\bar{\mathcal{A}}=\frac{1}{B}\sum_{b=1}^{B}\mathcal{A}_b$, where $\mathcal{A}_b$ is the top-1 accuracy over all observed classes after stage $b$.

\subsection{Benchmark Comparison}

We compare \name with state-of-the-art CIL methods on nine benchmarks, with the
results reported in Table~\ref{tab:benchmark} and
Figure~\ref{fig:incremental_curves}. Overall, \name achieves the best average
incremental and final accuracy in 16 settings, supporting the effectiveness
of bidirectional cross-modal collaboration. Visual prompt methods such as
DualPrompt and CODA-Prompt are less competitive because they adapt visual
inputs without explicitly exploiting textual information. CLIP-based methods
including RAPF, CLG-CBM, PROOF, and BOFA better leverage pretrained
image--text knowledge, but do not establish a sequential interaction in which
visual information enriches text and the refined text then guides vision. 

\begin{figure*}[t]
    \centering
    \captionsetup[subfigure]{font=normalsize}
    \begin{subfigure}[t]{0.338\linewidth}
        \centering
        \includegraphics[width=\linewidth]{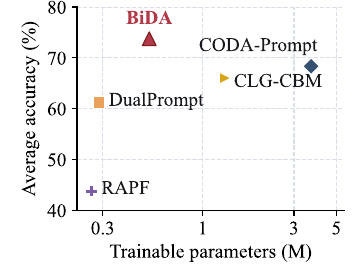}
        \caption{Trainable parameters}
        \label{fig:analysis_parameters}
    \end{subfigure}\hfill
    \begin{subfigure}[t]{0.338\linewidth}
        \centering
        \includegraphics[width=\linewidth]{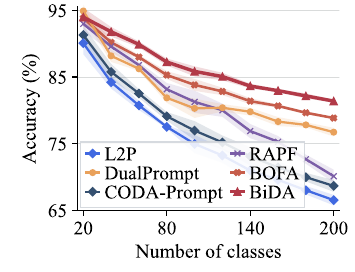}
        \caption{Class-order robustness}
        \label{fig:analysis_class_order}
    \end{subfigure}\hfill
    \begin{subfigure}[t]{0.322\linewidth}
        \centering
        \includegraphics[width=\linewidth]{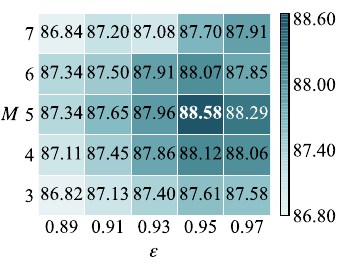}
        \caption{Hyperparameter sensitivity}
        \label{fig:analysis_sensitivity}
    \end{subfigure}
    \caption{Further analyses. (a) Trainable parameters on Aircraft. (b) Mean accuracy and one-standard-deviation bands across class orders on ImageNet-R. (c) Average incremental accuracy (\%) across $M$ and $\epsilon$ on SUN.}
    \label{fig:further_analysis}
\end{figure*}

\begin{table}[t]
    \centering
    \begin{tabular*}{\columnwidth}{@{\extracolsep{\fill}}lcc@{}}
        \toprule
        Variant & $\bar{\mathcal{A}}$ (\%) & $\mathcal{A}_B$ (\%) \\
        \midrule
        ZS-CLIP (frozen)  & 81.80 & 71.38 \\
        w/o GP            & 88.70 & 82.59 \\
        w/o T2V           & 88.55 & 81.77 \\
        T2V w/ Class Name & 86.51 & 79.28 \\
        \midrule
        \name & \textbf{90.76} & \textbf{85.27} \\
        \bottomrule
    \end{tabular*}
    \caption{CIFAR100 B0 Inc10 ablation. $\bar{\mathcal{A}}$ and $\mathcal{A}_B$ are average incremental and final accuracy.}
    \label{tab:bida_ablation}
\end{table}

\subsection{Further Analysis}

\noindent\textbf{Ablation variants.}
Table~\ref{tab:bida_ablation} reports top-1 accuracy over all seen
classes on CIFAR100 B0 Inc10, with frozen ZS-CLIP as a reference.
The \textit{w/o GP} variant removes gradient projection from the shared
mappings, and \textit{w/o T2V} retains visually enriched text for
classification while disabling text-guided visual adjustment. \textit{T2V w/ Class Name} uses class-name embeddings instead of visually enriched textual representations to guide visual adaptation. Its lower final accuracy relative to the other ablations supports enriched text.

\noindent\textbf{Parameter efficiency.}
On Aircraft B0 Inc10, \name achieves higher accuracy than CODA-Prompt and
CLG-CBM at a lower reported trainable parameter count
(Figure~\ref{fig:analysis_parameters}). The current adapter and shared mappings
contribute $\mathcal{N}_{\mathrm{train}}=2dr+d_h d_t+2r d_t$ trainable matrix
parameters per stage.

\noindent\textbf{Multiple runs.}
To evaluate the robustness of different algorithms, we also consider
incremental learning with different task orders.
We repeat the ImageNet-R B0 Inc20 experiment using three different
class orders generated with random seeds 1993, 1994, and 1995.
Figure~\ref{fig:further_analysis}(b) reports the mean and standard
deviation across experimental runs. The narrow variation bands show
that the performance gains remain stable across different class orders.
This consistency rules out dependence on the default class order.

\noindent\textbf{Hyperparameter sensitivity.}
\name has two main hyperparameters: the number of visual tokens $M$ for
textual enrichment and the retained energy threshold $\epsilon$ for
gradient projection. We evaluate their robustness on an independent validation
set under the SUN B0 Inc30 setting by varying $M$ over
$\{3,4,5,6,7\}$ and $\epsilon$ over
$\{0.89,0.91,0.93,0.95,0.97\}$. Figure~\ref{fig:further_analysis}(c)
reports the average incremental accuracy across all settings. Performance
remains stable throughout the grid, demonstrating robustness to both
hyperparameters. The method remains stable without precise tuning.

\begin{figure}[t]
    \centering
    \begin{subfigure}[t]{0.48\linewidth}
        \centering
        \includegraphics[width=\linewidth]{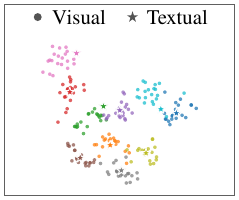}
        \phantomsubcaption
        \caption*{\normalsize (\thesubfigure) Independent adaptation}
    \end{subfigure}\hfill
    \begin{subfigure}[t]{0.48\linewidth}
        \centering
        \includegraphics[width=\linewidth]{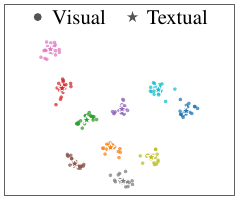}
        \phantomsubcaption
        \caption*{\normalsize (\thesubfigure) \name}
    \end{subfigure}
    \caption{t-SNE visualizations of the embedding space on Aircraft dataset. (a) independent adaptation and (b) \name.}
    \label{fig:tsne_crossmodal}
\end{figure}

\noindent\textbf{Cross-modal visualization.}
Figure~\ref{fig:tsne_crossmodal} compares joint t-SNE projections of the
image and text embeddings on Aircraft. For independent adaptation, we train an adapter on the frozen visual encoder's outputs and learn class prompts for the frozen text encoder. 
The comparison highlights two advantages of \name. First, visual features
form more compact class-wise groups and align more closely with same-class textual embeddings. Second, the separation between classes is better preserved after adaptation with \name, suggesting reduced interference from newly learned classes.  

\section{Conclusion}
We present \name, an exemplar-free framework for coordinated vision-to-text
and text-to-vision adaptation in CLIP-based CIL. V2T enriches textual
representations with class-specific visual information, and T2V uses the
refined textual responses to adjust the visual distribution. Gradient
projection preserves the shared cross-modal mappings on retained historical
subspaces. By combining modality-specific adaptation with historical
protection, \name preserves the ordered exchange of complementary information
across tasks. Experiments across nine benchmarks demonstrate consistent gains across diverse domains and incremental schedules.

\section*{Acknowledgments}
This work was supported in part by the Basic Research Program of Jiangsu (BK20251251), NSFC
(62506160), JSTJ-2025-147, Fundamental and Interdisciplinary Disciplines Breakthrough Plan of the
Ministry of Education of China (No. JYB2025XDXM118), the 111 Center (No. B26023), and the
Collaborative Innovation Center of Novel Software Technology and Industrialization. 
\FloatBarrier
\bibliographystyle{aaai2027}
\bibliography{AAAI27_Submission}

\end{document}